\documentclass[11pt]{article}

\usepackage{booktabs}
\usepackage{amsmath}
\usepackage{graphicx}
\usepackage[letterpaper,margin=1in]{geometry}
\usepackage{natbib}
\usepackage{placeins}
\usepackage{multirow}
\usepackage[colorlinks=true,citecolor=blue,linkcolor=blue,urlcolor=blue]{hyperref}

\title{Fine-Tuning Large Models on Smaller GPUs: Does Streaming the Model One Layer at a Time (Layer-Streamed QLoRA) Match Standard QLoRA?}
\author{
Ashwini Mandal$^{\dagger}$, Kashish Bataju$^{*}$, Projan Shakya$^{*}$, Supriya Adhikari,\\
Shreya Shrestha, Kristina Ghimire, Vaghawan Ojha\\[0.5em]
\normalsize E.K. Solutions Pvt. Ltd.\\[0.5em]
}
\date{December, 2026}

\begin{document}
\maketitle
\begingroup
\renewcommand{\thefootnote}{\fnsymbol{footnote}}
\footnotetext[2]{Primary author.}
\footnotetext[1]{Equal contribution.}
\endgroup
\setcounter{footnote}{2}

\begin{abstract}

Fine-tuning adapts pretrained large language models (LLMs) to specific tasks and domains, but full-parameter fine-tuning requires substantial GPU memory and computational resources. Low-Rank Adaptation (LoRA) addresses this limitation by freezing pretrained weights and learning lightweight low-rank matrices. QLoRA further reduces memory requirements by quantizing the frozen model weights to 4-bit precision while maintaining trainable LoRA adapters. However, fine-tuning large quantized models are still constrained by GPU memory capacity. Layer-Streamed QLoRA addresses this challenge by keeping only a subset of model layers in GPU memory at a time and transferring layers between CPU and GPU as they are needed during the forward and backward passes. This reduces peak GPU memory use, at the cost of additional data-transfer overhead. We compare standard QLoRA and layer-streamed QLoRA on twelve configurations from the Phi-3, Qwen3, and Qwen3.5 families, spanning 0.6B to 32B parameters and fine-tuned on Dolly-15k. Ten configurations used the same GPU for both methods; the two largest standard runs used a second GPU. Across the twelve model configurations, benchmark scores are closely matched but not identical: the largest standard-versus-streamed gaps are 0.0099 on GSM8K and 0.0026 on MMLU, with no consistent direction favoring either method. Initial run final evaluation loss relative differences remain below 0.003, while logits and trained checkpoints are not numerically identical. We observed that streaming lowers peak GPU memory in every configuration, at the cost of 1.05× to 4.99× longer training on the same GPU, while retaining similar performance. This illustrates the possibility of training larger LLM models using lower computational resources.

\end{abstract}

\section{Introduction}

\begin{figure}[t]
\centering
\includegraphics[width=\textwidth]{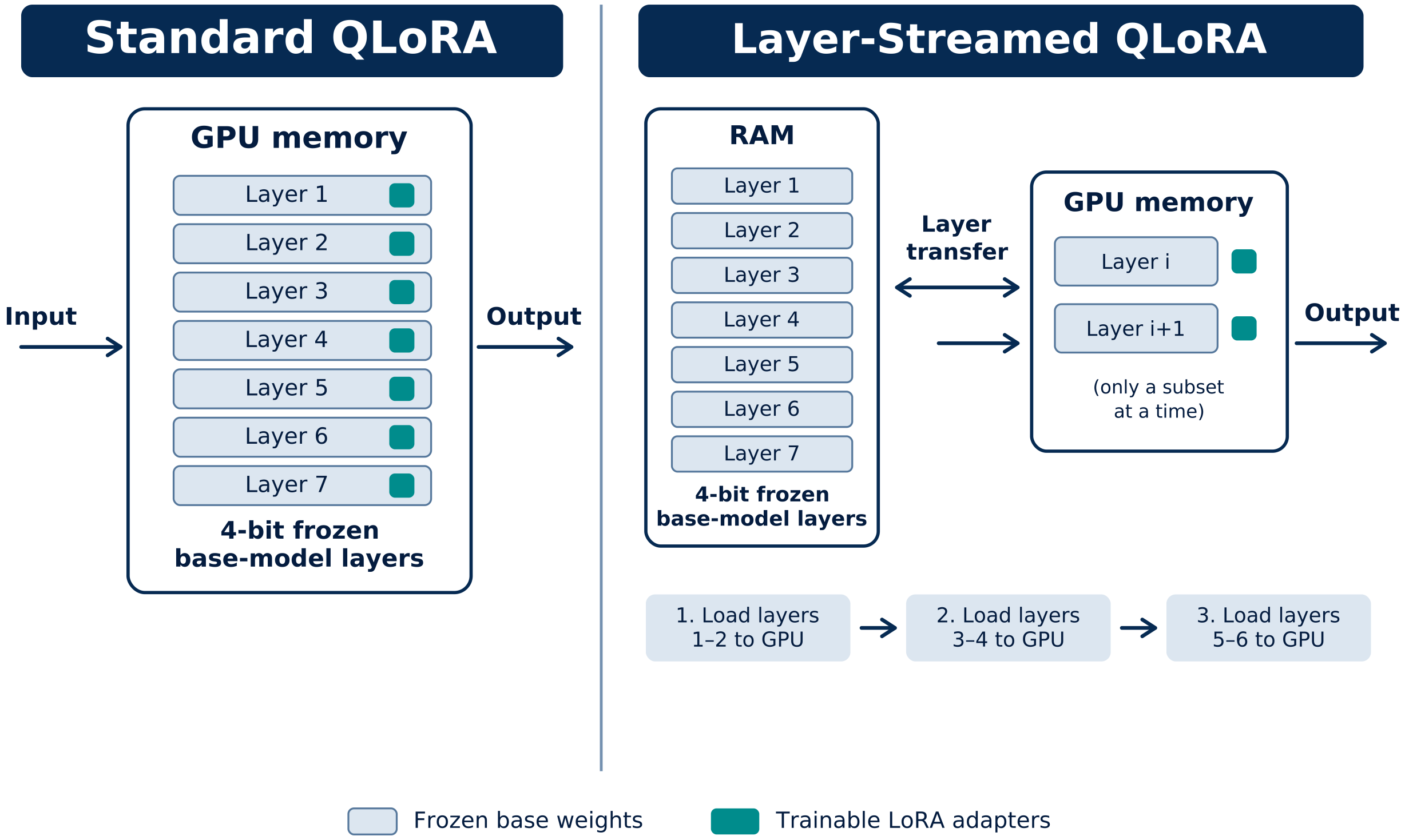}
\caption{Standard QLoRA keeps all frozen base-model layers in GPU memory, while layer-streamed QLoRA transfers subsets of layers from RAM as needed. Teal blocks indicate trainable LoRA adapters.}
\label{fig:streaming}
\end{figure}

Layer streaming is intended to make fine-tuning possible when keeping all decoder layers on the GPU is impractical; recent work by \citep{makazhan2026exact} demonstrates layer-streamed LoRA fine-tuning of an 8B model on a 4 GB laptop GPU. The cited system is a training runtime rather than a new model architecture or optimization objective. It keeps frozen decoder-layer weights in host RAM and the LoRA adapters, their gradients, and optimizer state on the GPU. During the forward pass, it copies layers one at a time into a small pool of preallocated GPU buffers; a CUDA stream can prefetch the next layer while the current one computes. In backpropagation, it reloads and recomputes each frozen layer, since those weights are needed to propagate gradients to adapters in earlier layers. The paper also checks streamed outputs and gradients against a standard run with the same numerical settings, because a decreasing loss alone does not guarantee that gradients are flowing correctly. This design reduces peak GPU memory by trading additional transfers and recomputation for keeping the full base model off the GPU. Figure~\ref{fig:streaming} illustrates the difference between standard and layer-streamed QLoRA \citep{dettmers2023qlora}. Whether streamed and standard training give the 'same result' depends on what is compared, since weights, losses, scores, and activations may each match to a different degree. Code, configurations, and evaluation scripts are available on GitHub.\footnote{Code and replication materials: \url{https://github.com/ekbanasolutions/layer-streaming-analysis}}

This work makes three contributions:
\begin{enumerate}
    \item We conduct a paired comparison of standard and layer-streamed QLoRA across twelve model configurations, with additional training-seed replications for three Qwen3.5 models.
    \item We compare the methods across downstream-task performance, training and evaluation behavior, adapter-weight similarity, hidden-state similarity, and execution-level logits and gradients.
    \item We measure peak GPU memory usage and training runtime for same GPU comparison.
\end{enumerate}

\section{Setup}

Our experiments pair standard and streamed QLoRA on the same base model and data. The model families are Phi-3-mini (3.8B) and Phi-3-medium (14B) \citep{abdin2024phi}; Qwen3 at 0.6B, 1.7B, 4B, 8B, 14B, and 32B \citep{qwen2025qwen3}; and Qwen3.5 at 2B, 4B, 9B, and 27B \citep{qwen2026qwen35}. All initial experiments use training seed 1234. Three Qwen3.5 configurations (2B, 4B, and 9B) were rerun with seed 42 to check sensitivity to the seed; those replication results are reported separately. Every model is fine-tuned for 3 epochs on Databricks Dolly-15k, formatted as instruction--response pairs \citep{conover2023dolly}, with a 10\% validation split. Input tokens are capped at 2048, as higher token lengths fills a 24GB GPU even before gradient checkpointing. So, a row is dropped when the instruction fills the window, leaving no room for the response. Phi-3 and Qwen tokenize the text differently, leaving 14,979 and 14,986 rows in the training data. Both the runs in each study use identical training data. MMLU \citep{hendrycks2021mmlu} and GSM8K \citep{cobbe2021gsm8k} are held-out benchmarks and are not part of the training data. With batch size 1 and gradient accumulation 4, these row counts yield final steps 10113 for Phi-3 and 10116 for Qwen.

Every model uses NF4 (4-bit NormalFloat) weights with bfloat16 compute, LoRA rank 64, alpha 16, and dropout 0.05. The optimizer is AdamW at learning rate $2\times10^{-5}$, with a cosine schedule and warmup ratio 0.03. The standard and streamed runs adapt the same modules, taken from each architecture's library defaults. We use gradient checkpointing to limit activation memory. In standard NF4 runs, this lets the model fit in 24 GB with a 2048-token context by recomputing each layer's activations during backpropagation. Streamed runs also recompute each layer during backpropagation, because they reload its weights at that stage.

For the ten configurations other than Qwen3.5-27B and Qwen3-32B, both runs used a 24 GB RTX 3090. Standard runs for Qwen3.5-27B and Qwen3-32B did not fit on the RTX 3090, so they used an NVIDIA A100-SXM4-80GB, while their streamed runs still used the RTX 3090.

We compare the experiments using MMLU and GSM8K scores, the maximum relative difference in training loss, the relative difference in final evaluation loss, weight-space similarity (cosine, static CKA, Recall@5) on the merged updates, activation-space similarity [\cite{gebhart2019characterizingshapeactivationspace}] (dynamic CKA), peak VRAM, wall-clock time, and logit and gradient agreement tests. Relative differences are symmetric: the absolute difference is divided by the larger of the two magnitudes, with a small floor ($10^{-12}$) to avoid division by zero. MMLU is lm-eval's [\cite{eval-harness}] \texttt{mmlu} group, scored as 0-shot multiple-choice accuracy. GSM8K is lm-eval's \texttt{gsm8k} task, 5-shot greedy generation scored by strict exact match, with generation capped at 256 new tokens or earlier. 

We compare the standard and streamed LoRA updates in weight space using three metrics. Cosine similarity measures the angle between the two updates after flattening them into vectors. Static CKA is linear CKA \citep{pmlr-v97-kornblith19a} applied to the update matrices, where each row is an output neuron and each column is mean-centered across rows. Recall@5 measures row-level agreement: for each row of the standard update, we check whether the streamed row with the same index is among its five most cosine-similar streamed rows (ties count as hits), and report the fraction of rows for which this holds. The search is one-way, from standard rows to streamed rows. 

Beyond weight-space comparisons, we measure how similar the standard and streamed methods are in activation space and verify that their outputs and gradients agree numerically. Dynamic CKA measures how similar the hidden-state activations of the standard and streamed models are on the same inputs. We feed the first 128 training instructions through each model, one prompt at a time, with each instruction wrapped as the user turn of that model's chat template and truncated to 256 tokens. At the embedding output and at every layer, we collect the hidden states and stack the tokens as rows and the hidden dimensions as columns. We then compute linear CKA between the standard and streamed activation matrices at that layer, and report the mean over layers. Two further checks test numerical agreement directly. The initialization check compares logits and adapter gradients between fresh NF4 builds that share the same randomized non-zero adapter. It then compares five-step loss curves, and finally checks that rebuilding the streamed model with the same seed reproduces its own outputs. The post-training check loads each run's final trained adapters and compares logits and adapter gradients.

\section{Results}

\subsection{Downstream task quality}

Table~\ref{tab:benchmarks} reports base, standard, and streamed MMLU and GSM8K scores for the twelve configurations, along with the absolute difference (Abs. Diff) between the standard and streamed scores. The base-model scores serve as reference points for evaluating the effect of fine-tuning. On GSM8K, both fine-tuning approaches score below their corresponding base models across four model sizes. Specifically, the base-model scores and the corresponding standard/streamed fine-tuning scores are: Qwen3-1.7B (0.6300; 0.5830/0.5830), Qwen3-4B (0.8287; 0.7915/0.7908), Qwen3-8B (0.8499; 0.8332/0.8370), and Qwen3.5-9B (0.8271; 0.8120/0.8097). Those base checkpoints are already post-trained, both fine-tuning approaches show similar drops, so the drop is not a streaming effect. One possible explanation is that fine-tuning on Dolly-15k shifts the checkpoints away from some behaviors measured by GSM8K; the present experiments do not isolate this explanation.

Standard and streamed scores are close in every pair. The biggest gaps, 0.0099 on GSM8K and 0.0026 on MMLU, both come from Qwen3-0.6B. The base GSM8K scores for Qwen3-32B (0.6376) and Qwen3.5-27B (0.3472) fall below the next-smaller models, while their MMLU bases do not. To find out why, we reran the GSM8K setup on the first 50 test items and evaluated every generation. For Qwen3-32B, all 16 wrong answers hit the 256-token limit before reaching a final \texttt{\#\#\#\#} answer, and none contained a \texttt{<think>} block. For Qwen3.5-27B, every generation started with \texttt{<think>}. Generations that never closed the think block were cut off before giving an answer and scored zero, while most of those that finished were correct. The low base scores therefore reflect the 256-token limit, not weak math ability.

\begin{table*}[t]
\centering
\footnotesize
\setlength{\tabcolsep}{4pt}
\caption{Downstream scores. Abs. Diff is the absolute standard-versus-streamed difference.}
\vspace{2pt}\label{tab:benchmarks}
\begin{tabular}{lrrrr}
\toprule
\multicolumn{5}{c}{\textbf{GSM8K}} \\
Model & Base & Standard & Streamed & Abs. Diff \\
\midrule
\multicolumn{5}{c}{\textbf{Phi-3}} \\
Mini (3.8B) & 0.6725 & 0.7384 & 0.7430 & 0.0045 \\
Medium (14B) & 0.7339 & 0.8089 & 0.8089 & 0.0000 \\
\addlinespace
\multicolumn{5}{c}{\textbf{Qwen3}} \\
0.6B & 0.2638 & 0.2964 & 0.2866 & \textbf{0.0099} \\
1.7B & 0.6300 & 0.5830 & 0.5830 & 0.0000 \\
4B & 0.8287 & 0.7915 & 0.7908 & 0.0008 \\
8B & 0.8499 & 0.8332 & 0.8370 & 0.0038 \\
14B & 0.8650 & 0.8704 & 0.8772 & 0.0068 \\
32B & 0.6376 & 0.8749 & 0.8696 & 0.0053 \\
\addlinespace
\multicolumn{5}{c}{\textbf{Qwen3.5}} \\
2B & 0.4936 & 0.5603 & 0.5542 & 0.0061 \\
4B & 0.7324 & 0.7756 & 0.7756 & 0.0000 \\
9B & 0.8271 & 0.8120 & 0.8097 & 0.0023 \\
27B & 0.3472 & 0.8878 & 0.8848 & 0.0030 \\
\midrule
\multicolumn{5}{c}{\textbf{MMLU}} \\
Model & Base & Standard & Streamed & Abs. Diff \\
\midrule
\multicolumn{5}{c}{\textbf{Phi-3}} \\
Mini (3.8B) & 0.6763 & 0.7013 & 0.6998 & 0.0014 \\
Medium (14B) & 0.7550 & 0.7599 & 0.7605 & 0.0006 \\
\addlinespace
\multicolumn{5}{c}{\textbf{Qwen3}} \\
0.6B & 0.3443 & 0.4246 & 0.4271 & \textbf{0.0026} \\
1.7B & 0.5337 & 0.5207 & 0.5211 & 0.0004 \\
4B & 0.6667 & 0.6723 & 0.6699 & 0.0024 \\
8B & 0.7174 & 0.7136 & 0.7139 & 0.0004 \\
14B & 0.7668 & 0.7640 & 0.7641 & 0.0001 \\
32B & 0.8033 & 0.8059 & 0.8057 & 0.0001 \\
\addlinespace
\multicolumn{5}{c}{\textbf{Qwen3.5}} \\
2B & 0.5738 & 0.5959 & 0.5947 & 0.0012 \\
4B & 0.7320 & 0.7405 & 0.7406 & 0.0001 \\
9B & 0.7715 & 0.7666 & 0.7658 & 0.0008 \\
27B & 0.8410 & 0.8538 & 0.8547 & 0.0009 \\
\bottomrule
\end{tabular}
\end{table*}

\subsection{Replication across training seeds}

Table~\ref{tab:replication} compares two sources of variation: the method (standard vs.\ streamed QLoRA at the same seed) and the random seed (seed 42 vs.\ 1234 for the same method). For the 2B and 4B models, changing the seed shifts scores far more than changing the method. For example, at 2B on GSM8K the seed gap is about 0.05 for both methods, while the method gap is at most 0.0061. Across all model sizes, method gaps stay below 0.0061 on GSM8K and 0.0014 on MMLU. The 9B model does not follow this pattern: seed gaps there (at most 0.0030 on GSM8K and 0.0005 on MMLU) are similar in size to method gaps. The revalidation results in Section~\ref{sec:revalidation-on-a100} do not show the same pattern either.

\begin{table*}[t]
\centering
\footnotesize
\setlength{\tabcolsep}{5pt}
\caption{Absolute score differences for the Qwen3.5 replications. Across-method: standard-versus-streamed at a fixed seed. Within-method: seed 42 versus seed 1234 for a fixed method.}
\label{tab:replication}
\vspace{2pt}
\begin{tabular}{llrrrr}
\toprule
& & \multicolumn{2}{c}{Across-method} & \multicolumn{2}{c}{Within-method} \\
\cmidrule(lr){3-4} \cmidrule(lr){5-6}
Task & Size & Seed 42 & Seed 1234 & Standard & Streamed \\
\midrule
\multirow{3}{*}{GSM8K}
& 2B & 0.0045 & 0.0061 & 0.0508 & 0.0493 \\
& 4B & 0.0015 & 0.0000 & 0.0099 & 0.0084 \\
& 9B & 0.0038 & 0.0023 & 0.0015 & 0.0030 \\
\addlinespace
\multirow{3}{*}{MMLU}
& 2B & 0.0014 & 0.0012 & 0.0145 & 0.0147 \\
& 4B & 0.0004 & 0.0001 & 0.0133 & 0.0130 \\
& 9B & 0.0000 & 0.0008 & 0.0003 & 0.0005 \\
\bottomrule
\end{tabular}
\end{table*}

\subsection{Training trajectory}

Table~\ref{tab:loss} summarizes the training loss and final evaluation loss comparisons. Training loss differences compare the two methods at matching logged steps; we report the largest difference across steps logged for both runs, using the later step if the maximum occurs more than once. Final evaluation loss differences compare each run's last logged validation loss. In every pair, the training loss of the two methods stays within 2.2\% at all logged steps. The largest gap is 2.19\% (Phi-3-medium at step 140), and the smallest is 0.67\% (Qwen3-32B at step 130). The largest gap usually appears early, between steps 100 and 170. The one exception is Qwen3-14B, where it appears later at step 710. Final evaluation loss differs by at most 0.28\% (Qwen3-1.7B), and by as little as 0.006\% (Qwen3-0.6B).

\begin{table*}[!htbp]
\centering
\footnotesize
\setlength{\tabcolsep}{4pt}
\caption{Comparison of training trajectories. The table reports the maximum relative difference between the standard and streamed training losses, the training step at which that maximum occurs, and the final evaluation-loss relative difference.}\label{tab:loss}
\vspace{2pt}
\begin{tabular}{lrrr}
\toprule
Model & Max train loss rel. diff & Step of max diff. & Final eval loss rel. diff \\
\midrule
\multicolumn{4}{c}{\textbf{Phi-3}} \\
Mini (3.8B) & 0.0152 & 170 & 0.001326 \\
Medium (14B) & \textbf{0.0219} & 140 & 0.000319 \\
\addlinespace
\multicolumn{4}{c}{\textbf{Qwen3}} \\
0.6B & 0.0090 & 100 & 0.000062 \\
1.7B & 0.0079 & 150 & \textbf{0.002817} \\
4B & 0.0086 & 100 & 0.001343 \\
8B & 0.0084 & 160 & 0.000366 \\
14B & 0.0184 & 710 & 0.000818 \\
32B & 0.0067 & 130 & 0.000644 \\
\addlinespace
\multicolumn{4}{c}{\textbf{Qwen3.5}} \\
2B & 0.0106 & 100 & 0.000229 \\
4B & 0.0202 & 110 & 0.000303 \\
9B & 0.0183 & 110 & 0.001041 \\
27B & 0.0108 & 140 & 0.000201 \\
\bottomrule
\end{tabular}
\end{table*}

\subsection{Weight-space and activation-space comparison}

Table~\ref{tab:weights} summarizes the weight-space and activation-space metrics for the twelve configurations. In weight space, the merged updates are related but far from identical. Cosine similarity ranges from 0.1848 to 0.7579, and Recall@5 stays low (0.0032-0.0631). Static CKA is much higher, ranging from 0.8992 to 0.9843, so the updates are more alike in structure than their flattened vectors are. The two lowest static CKA values are Qwen3.5-27B (0.8992) and Phi-3-medium (14B) (0.8994). In activation space, dynamic CKA ranges from 0.92284 (Phi-3-medium, 14B) to 0.99997 (Qwen3-0.6B), and the other eleven models are all at 0.994 or above.

Weight-space similarity and activation-space similarity do not always agree. Qwen3.5-27B has a low static CKA but a high dynamic CKA (0.99760). Qwen3-0.6B has the lowest cosine similarity (0.1848) but the highest dynamic CKA (0.99997). It also has the largest benchmark gaps in the study, though they are still small (0.0099 on GSM8K and 0.0026 on MMLU). Phi-3-medium (14B) shows the reverse pattern: it has the lowest dynamic CKA, yet its GSM8K scores are identical (difference 0.0000).

Cosine similarity and Recall@5 compare the weight updates themselves, not how the models behave. Two runs can learn quite different updates and still produce similar hidden states and similar benchmark scores. No single similarity measure is enough to determine whether the two methods behave alike. CKA scores are also not proof that the updates match, since even a high static CKA only means their structure is similar.

\begin{table*}[t]
\centering
\footnotesize
\setlength{\tabcolsep}{3pt}
\caption{Weight-space and activation-space comparison. Cosine, static CKA, and Recall@5 are averaged across the weight matrices adapted with LoRA. Dynamic CKA is the mean over layers of hidden-state CKA.}\label{tab:weights}
\vspace{2pt}
\begin{tabular}{lrrrrr}
\toprule
Model & Modules & Cosine & Static CKA & Dynamic CKA & R@5 \\
\midrule
\multicolumn{6}{c}{\textbf{Phi-3}} \\
Mini (3.8B) & 128 & 0.3436 & 0.9537 & 0.99449 & 0.0071 \\
Medium (14B) & 160 & 0.3816 & 0.8994 & \textbf{0.92284} & 0.0033 \\
\addlinespace
\multicolumn{6}{c}{\textbf{Qwen3}} \\
0.6B & 56 & \textbf{0.1848} & 0.9670 & \textbf{0.99997} & \textbf{0.0631} \\
1.7B & 56 & 0.4893 & 0.9666 & 0.99995 & 0.0226 \\
4B & 72 & 0.5281 & 0.9702 & 0.99900 & 0.0136 \\
8B & 72 & 0.6595 & \textbf{0.9843} & 0.99995 & 0.0131 \\
14B & 80 & \textbf{0.7579} & 0.9623 & 0.99960 & 0.0154 \\
32B & 128 & 0.6550 & 0.9344 & 0.99806 & 0.0131 \\
\addlinespace
\multicolumn{6}{c}{\textbf{Qwen3.5}} \\
2B & 48 & 0.2223 & 0.9685 & 0.99993 & 0.0225 \\
4B & 64 & 0.3273 & 0.9740 & 0.99980 & 0.0086 \\
9B & 64 & 0.4620 & 0.9766 & 0.99976 & 0.0051 \\
27B & 128 & 0.5760 & \textbf{0.8992} & 0.99760 & \textbf{0.0032} \\
\bottomrule
\end{tabular}
\end{table*}

\subsection{Logit and Gradient Agreement}

In all twelve LLM configurations, standard and streamed execution do not produce identical logits and gradients. Table~\ref{tab:mechanism} reports the initialization check, in which the standard and streamed runs start from identical copies of the same randomized, non-zero adapter and are compared over five training steps. Because the initialization is the same, the observed differences in logits, gradients, and losses come from the execution paths. Maximum absolute  logit differences range from 0.5312 to 6.4844, and worst adapter-gradient differences range from 0.0040 to 0.0625. Across the five training steps, the relative loss difference between standard and streamed builds ranges from 0.0065 to 0.1743. Rebuilding the streamed model with the same seed reproduces its loss exactly, with zero difference in every case.

\begin{table}[!htbp]
\centering
\footnotesize
\setlength{\tabcolsep}{3pt}
\caption{Initialization check of standard and streamed execution. Logit max-abs is the largest absolute logit difference, Grad worst is the largest adapter-gradient difference, and Loss relative\ is the relative difference in loss over five training steps.}\label{tab:mechanism}
\vspace{2pt}
\begin{tabular}{lrrr}
\toprule
Model & Logit max-abs & Grad worst & Loss relative \\
\midrule
\multicolumn{4}{c}{\textbf{Phi-3}} \\
Mini (3.8B) & 2.1289 & 0.0107 & \textbf{0.1743} \\
Medium (14B) & \textbf{6.4844} & 0.0332 & 0.1324 \\
\addlinespace
\multicolumn{4}{c}{\textbf{Qwen3}} \\
0.6B & 4.0550 & 0.0176 & 0.0086 \\
1.7B & 1.8532 & 0.0129 & 0.0068 \\
4B & 1.7910 & 0.0137 & 0.0081 \\
8B & 2.3144 & 0.0325 & 0.0096 \\
14B & 2.6273 & \textbf{0.0625} & 0.0134 \\
32B & 2.2969 & 0.0040 & 0.0075 \\
\addlinespace
\multicolumn{4}{c}{\textbf{Qwen3.5}} \\
2B & 0.8151 & 0.0195 & 0.0178 \\
4B & 1.1137 & 0.0547 & 0.0573 \\
9B & 0.5312 & 0.0215 & 0.0144 \\
27B & 4.5625 & 0.0118 & 0.0065 \\
\bottomrule
\end{tabular}
\end{table}

Table~\ref{tab:checkpoints} reports the post-training check, which compares logits and adapter gradients between the final standard and streamed checkpoints. Each comparison attaches the standard and streamed adapters from a completed run to a fresh NF4 base. The logits are not equal. For Qwen3-32B the maximum absolute difference in logits is 1.2598, and for Qwen3.5-27B it is 1.2812. We found similar results during our revalidation of all experiments on A100 mentioned in section \ref{sec:revalidation-on-a100}. At the final checkpoint, maximum absolute logit differences range from 0.7344 to 7.3125 and worst gradient differences from 0.0496 to 0.7351.

\subsection{Efficiency}

Table~\ref{tab:efficiency} reports runtime and peak VRAM for each experiment. Streaming lowers reported peak VRAM in every experiment. Peak memory for Qwen3.5-27B is 32.6 GB standard and 10.7 GB streamed; for Qwen3-32B it is 28.9 GB and 7.3 GB.
Same-device runtime ratios range from 1.24$\times$ to 4.99$\times$ for Qwen3 (0.6B to 14B), with one small dip at Qwen3-4B (1.78$\times$, just under Qwen3-1.7B's 1.83$\times$). We observed similar dip for Qwen3-4B when revalidated on A100.

\begin{table}[!t]
\centering
\footnotesize
\setlength{\tabcolsep}{3pt}
\renewcommand{\arraystretch}{0.95}
\caption{Post-training check of standard and streamed execution.}\label{tab:checkpoints}
\vspace{2pt}
\begin{tabular}{lrr}
\toprule
Model & Logit max-abs & Worst grad \\
\midrule
\multicolumn{3}{c}{\textbf{Phi-3}} \\
Mini (3.8B) & 1.0000 & 0.2922 \\
Medium (14B) & 2.0625 & 0.4788 \\
\addlinespace[2pt]
\multicolumn{3}{c}{\textbf{Qwen3}} \\
0.6B & 3.4609 & 0.6732 \\
1.7B & 3.3750 & 0.5686 \\
4B & \textbf{7.3125} & 0.4971 \\
8B & 1.7812 & 0.7229 \\
14B & 4.5469 & 0.3597 \\
32B & 1.2598 & 0.1835 \\
\addlinespace[2pt]
\multicolumn{3}{c}{\textbf{Qwen3.5}} \\
2B & 0.7344 & 0.1435 \\
4B & 1.2500 & 0.0715 \\
9B & 2.6777 & \textbf{0.7351} \\
27B & 1.2812 & 0.0496 \\
\bottomrule
\end{tabular}
\vspace{6pt}
\caption{Runtimes are in seconds and peak VRAM is in GB. Ratio columns show streamed-run values divided by standard-run values.}\label{tab:efficiency}
\vspace{2pt}
\begin{tabular}{lrrrrrr}
\toprule
Model & \shortstack{Standard\\Runtime} & \shortstack{Streamed\\Runtime} & \shortstack{Runtime\\Ratio} & \shortstack{Standard\\VRAM} & \shortstack{Streamed\\VRAM} & \shortstack{Peak-VRAM\\Ratio} \\
\midrule
\multicolumn{7}{c}{\textbf{Phi-3}} \\
Mini (3.8B) & 13442 & 29616 & 2.20 & 5.0 & 2.2 & 0.44 \\
Medium (14B) & 25953 & 100983 & 3.89 & 12.2 & 4.5 & 0.37 \\
\addlinespace[2pt]
\multicolumn{7}{c}{\textbf{Qwen3}} \\
0.6B & 13036 & 16153 & 1.24 & 4.9 & 4.0 & 0.82 \\
1.7B & 12278 & 22497 & 1.83 & 6.5 & 4.5 & 0.69 \\
4B & 15835 & 28197 & 1.78 & 8.3 & 4.9 & 0.59 \\
8B & 17129 & 66897 & 3.91 & 14.0 & 5.7 & 0.41 \\
14B & 22918 & 114334 & \textbf{4.99} & 19.0 & 6.4 & 0.34 \\
32B & 32544 & 242664 & 7.46 & 28.9 & 7.3 & 0.25 \\
\addlinespace[2pt]
\multicolumn{7}{c}{\textbf{Qwen3.5}} \\
2B & 13404 & 14075 & \textbf{1.05} & 9.7 & 7.1 & 0.73 \\
4B & 17716 & 27034 & 1.53 & 11.9 & 7.6 & 0.64 \\
9B & 18517 & 78487 & 4.24 & 19.8 & 8.7 & 0.44 \\
27B & 56786 & 209042 & 3.68 & 32.6 & 10.7 & 0.33 \\
\bottomrule
\end{tabular}
\end{table}

\subsection{Revalidation of experiments on A100}
\label{sec:revalidation-on-a100}
We reran all 12 experiments on a single A100-SXM4-80GB with both runs of every pair on that GPU. The batch size was raised to fill the larger available compute and reduce the training time: 4 for Qwen3.5-27B, 8 for Qwen3-8B/14B/32B, Qwen3.5-2B/4B/9B, and Phi-3 medium, 16 for Qwen3-0.6B/1.7B/4B, and 32 for Phi-3-mini, with gradient accumulation 4. The runs of each pair keep the same batch size and train on the same data.

With batch 1 on the RTX 3090, streamed training took 1.05--4.99$\times$ as long as the standard training. However, on the A100, the streamed run is faster in eleven of the twelve pairs (0.83--0.99$\times$) and 1.10$\times$ for Qwen3.5-27B, the smallest batch size. Streaming copies each layer from RAM twice per step, once for the forward pass and once for the backward compute. That copy does not grow with the batch, while the layer's matrix multiplications do, so at these batches the copy finishes during the multiplication instead of adding a wait. The standard run then remains slower because it keeps every layer's weights in GPU memory while the same matrix multiplications run, whereas the streamed run holds only two layer buffers. This is our conjecture, and needs further study.

To separate the batch-size effect from the hardware change, we repeated Qwen3-0.6B runs on an RTX 4090 (48GB), once with the larger batch size of 8 and with batch size 1. Streamed training was slower at batch size 1 (1.06$\times$) and faster at the larger batch (0.95$\times$), so the sign of the runtime difference follows the batch size rather than the GPU model.

Downstream task quality does not change on the A100. Standard-versus-streamed GSM8K gaps are at most 0.0083 and MMLU gaps at most 0.0016, final evaluation loss relative differences stay at or below 0.0036, and streaming lowers peak VRAM in every pair (0.49--0.96$\times$). We also reran the seed replications on the A100. On GSM8K, the pattern seen at batch size 1 does not reappear: seed gaps never exceed method gaps.

\section{Discussion}

The scores on downstream tasks did not differ significantly between the two methods. Streaming did not change what the models learned, as far as these task-level measures can tell. Changing the seed within the same method produced larger differences than changing the method. The training trajectories of the two methods do not deviate, and the largest gaps usually appear in the early steps.

The weight-space analysis shows that the two methods do not produce the same updates, even with the same data and configuration. The three metrics used for weight-space analysis, also disagree with each other, because they measure different things. Static CKA is high because it captures the overall structure of the updates and is insensitive to rotation and scale. Cosine similarity is moderate because it compares the flattened updates entry by entry, so any difference lowers it. Recall@5 is low because it requires each row to be matched to its own counterpart among thousands of similar rows, a much stricter test. In contrast, activation-space similarity, measured by dynamic CKA, is high. A likely reason is that both models share the same frozen base weights, and the low-rank adapters change the hidden states only slightly. Dynamic CKA therefore stays high even when the weight updates differ.

Streaming lowers peak VRAM in every experiment, and the saving grows with model size. The saving comes at the cost of longer training at small batch sizes, although our A100 runs suggest that this overhead depends on batch size and can shrink or reverse at larger ones.

Standard and streamed execution produce different logits and gradients even from the same initial adapter, so the differences arise in execution, not initialization. Rerunning streaming with the same seed gives identical results, so the differences are not due to randomness. The post-training check shows that the final standard and streamed adapters also give different logits and gradients, so the numerical gap persists after training even though benchmark scores remain close.

\section{Limitations}

Our study covers twelve model configurations and one fine-tuning dataset. Only three Qwen3.5 configurations were rerun with a second seed, which is not enough to estimate run-to-run variability in general. Our seed replications give a reference for how much benchmark scores vary, but we have no standard-versus-standard comparison of logits, gradients, or weights, so we cannot say how much of the numerical difference is specific to streaming.

For Qwen3.5-27B and Qwen3-32B, the standard run used an A100 and the streamed run used an RTX 3090, so these two pairs cannot separate the effect of streaming from that of the hardware, especially for wall-clock time. Our batch-size results show that the runtime overhead depends on batch size, but we did not test why. The explanation we offer is a conjecture. We also did not test GPUs smaller than the 24 GB RTX 3090, where streaming matters most.

We evaluated only two benchmarks, MMLU and GSM8K, so other tasks may behave differently. We also did not analyze the structure of the weight updates in more detail, and because checkpoints were saved only near the end of training, we cannot tell when the logit differences first appear.

\section{Conclusion}

We compared standard and layer-streamed QLoRA on twelve model configurations and found that they reach similar downstream task scores and training and evaluation losses. The two methods are not numerically identical: their logits, gradients, and weight updates differ, although these differences did not produce measurable differences in task performance. Streaming lowers peak GPU memory in every experiment and made it possible to fine-tune Qwen3-32B and Qwen3.5-27B on a 24 GB GPU, where standard QLoRA did not fit. The cost is longer training time at small batch sizes, and our larger-batch runs on an A100 suggest that this overhead depends on batch size. Layer streaming is therefore a practical option when memory is the limiting factor, but users should validate it on their own task instead of assuming identical results.

\section*{Acknowledgements}

We would like to express our sincere gratitude to E.K. Solutions Pvt. Ltd. (EKbana Nepal) for generously providing
the time, resources, and support necessary to conduct this
research.

\bibliographystyle{plainnat}
\bibliography{references}

@InProceedings{pmlr-v97-kornblith19a,
  title = {Similarity of Neural Network Representations Revisited},
  author = {Kornblith, Simon and Norouzi, Mohammad and Lee, Honglak and Hinton, Geoffrey},
  booktitle = {Proceedings of the 36th International Conference on Machine Learning},
  pages = {3519--3529},
  year = {2019},
  editor = {Chaudhuri, Kamalika and Salakhutdinov, Ruslan},
  volume = {97},
  series = {Proceedings of Machine Learning Research},
  publisher = {PMLR}
}

@misc{makazhan2026exact,
  author = {Makazhan, Alpamys},
  title = {{Exact Layer Streaming}: {LoRA} Fine-Tuning of an {8B} Model on a {4 GB} Laptop GPU},
  year = {2026},
  month = aug,
  publisher = {Zenodo},
  doi = {10.5281/zenodo.21918325},
  url = {https://doi.org/10.5281/zenodo.21918325},
  note = {Version 3, preprint}
}

@misc{conover2023dolly,
  author = {Conover, Mike and others},
  title = {Free {Dolly}: Introducing the World's First Truly Open Instruction-Tuned {LLM}},
  year = {2023},
  month = apr,
  howpublished = {Databricks Blog},
  url = {https://www.databricks.com/blog/2023/04/12/dolly-first-open-commercially-viable-instruction-tuned-llm}
}

@inproceedings{dettmers2023qlora,
  author = {Dettmers, Tim and Pagnoni, Artidoro and Holtzman, Ari and Zettlemoyer, Luke},
  title = {{QLoRA}: Efficient Finetuning of Quantized Language Models},
  booktitle = {Advances in Neural Information Processing Systems},
  volume = {36},
  year = {2023},
  eprint = {2305.14314},
  archivePrefix = {arXiv}
}

@inproceedings{hendrycks2021mmlu,
  author = {Hendrycks, Dan and Burns, Collin and Basart, Steven and Zou, Andy and Mazeika, Mantas and Song, Dawn and Steinhardt, Jacob},
  title = {Measuring Massive Multitask Language Understanding},
  booktitle = {International Conference on Learning Representations},
  year = {2021},
  eprint = {2009.03300},
  archivePrefix = {arXiv}
}

@article{cobbe2021gsm8k,
  author = {Cobbe, Karl and others},
  title = {Training Verifiers to Solve Math Word Problems},
  journal = {arXiv preprint arXiv:2110.14168},
  year = {2021}
}

@article{abdin2024phi,
  author = {Abdin, Marah and others},
  title = {{Phi-3} Technical Report},
  journal = {arXiv preprint arXiv:2404.14219},
  year = {2024}
}

@article{qwen2025qwen3,
  author = {{Qwen Team}},
  title = {{Qwen3} Technical Report},
  journal = {arXiv preprint arXiv:2505.09388},
  year = {2025}
}

@misc{qwen2026qwen35,
  author = {{Qwen Team}},
  title = {{Qwen3.5}: Towards Native Multimodal Agents},
  year = {2026},
  month = feb,
  howpublished = {Qwen Blog},
  url = {https://qwen.ai/blog?id=qwen3.5}
}

@misc{gebhart2019characterizingshapeactivationspace,
      title={Characterizing the Shape of Activation Space in Deep Neural Networks}, 
      author={Thomas Gebhart and Paul Schrater and Alan Hylton},
      year={2019},
      eprint={1901.09496},
      archivePrefix={arXiv},
      primaryClass={cs.LG},
      url={https://arxiv.org/abs/1901.09496}, 
}

@misc{eval-harness,
  author       = {Gao, Leo and Tow, Jonathan and Abbasi, Baber and Biderman, Stella and Black, Sid and DiPofi, Anthony and Foster, Charles and Golding, Laurence and Hsu, Jeffrey and Le Noac'h, Alain and Li, Haonan and McDonell, Kyle and Muennighoff, Niklas and Ociepa, Chris and Phang, Jason and Reynolds, Laria and Schoelkopf, Hailey and Skowron, Aviya and Sutawika, Lintang and Tang, Eric and Thite, Anish and Wang, Ben and Wang, Kevin and Zou, Andy},
  title        = {The Language Model Evaluation Harness},
  month        = 07,
  year         = 2024,
  publisher    = {Zenodo},
  version      = {v0.4.3},
  doi          = {10.5281/zenodo.12608602},
  url          = {https://zenodo.org/records/12608602}
}

\end{document}